\documentclass[10pt]{article}

\usepackage[paper=letterpaper, textwidth=5.5in, textheight=9.0in, top=1.0in, centering]{geometry}
\usepackage[utf8]{inputenc}
\usepackage[T1]{fontenc}
\usepackage{times}
\usepackage{microtype}
\usepackage[numbers,sort&compress]{natbib}
\usepackage[hidelinks]{hyperref}
\usepackage{url}
\usepackage{booktabs}
\usepackage{amsfonts,amsmath}
\usepackage{nicefrac}
\usepackage{xcolor}
\usepackage{multirow}
\usepackage{graphicx}
\usepackage{listings}

\newcommand{\calj}{\textsc{Cal}}
\newcommand{\zsj}{\textsc{ZS}}

\title{\textbf{From Below Random to Safe RL Rewards: Failure Modes and Calibration Thresholds of Small GRPO Judges}}

\author{%
  Jiawei Xin\\
  Independent Researcher\\
  ORCID: 0009-0007-9343-5642\\
  \texttt{galaxyxjw@outlook.com}
  \and
  Minjie Chen\\
  PetroChina Southwest Oil \& Gasfield Company\\
  ORCID: 0000-0002-8270-5762\\
  \texttt{1269736732@qq.com}
}
\date{}

\begin{document}
\setlength{\emergencystretch}{2em}

\maketitle

\begin{abstract}
Deploying a frontier API model or human rater as an online reward inside Group Relative Policy Optimization (GRPO) is often latency- and cost-prohibitive: even a 150-step run requires nearly ten thousand online judge calls, motivating small local judges (0.8B--2B) as lightweight reward proxies. To isolate their failure modes and offline calibration thresholds without reference-judge noise, we study multi-constraint instruction following using a deterministic verifier as a controlled oracle testbed (99.3--100.0\% agreement with a frontier API judge under the same prompt). Our analysis maps a four-regime phase diagram. First, zero-shot 0.8B/2B judges rank responses below chance on the within-group signal consumed by GRPO (pairwise accuracy 0.433/0.437), as surface preferences---favoring longer, JSON-heavy, and even empty or truncated outputs---invert the oracle. Second, small-budget calibration (128--1,024 labels) crosses 0.50 in pairwise accuracy yet enters a high-hacking intermediate regime where the hacking rate rises to 0.12--0.18. Third, at $\ge$2,048 labels (up to 4,096, a 35-minute LoRA run), the hacking rate drops to 0.04--0.06 and 3-seed mean pairwise accuracy reaches 0.696$\pm$0.027. Fourth, over-training to epoch 16 degrades high-budget RL ($-5.44$ pp vs.\ epoch 5). Online, the calibrated 0.8B judge trains an 11$\times$ larger 9B policy within CI of the oracle and outperforms zero-shot and (at medium budget) random rewards, whereas a calibrated 2B judge with a higher hacking rate (0.072) falls below the base model at xhigh. Calibration transfers to an unseen structurally related family (0.302$\to$0.778) but not to a language-specific one; a blind non-Qwen audit prefers the calibrated policy to zero-shot 2B at both budgets (and to base at medium), with mostly non-significant differences on both-non-empty pairs. In-distribution gains do not transfer to IFBench.
\end{abstract}

\section{Introduction}
\label{sec:intro}

Reinforcement learning (RL) with group-based advantage estimation, notably Group Relative Policy Optimization (GRPO)~\citep{shao2024deepseekmath,deepseekai2025r1}, is a standard post-training paradigm for reasoning and instruction following. When tasks lack a programmatic verifier---or when evaluation extends beyond rule scripts---practitioners commonly rely on LLM-as-a-judge rewards~\citep{zheng2023judging,liu2026nonverifiable}. Querying a frontier API model or human rater \emph{online} inside an RL loop, however, rapidly hits cost and latency ceilings: a 150-step GRPO run with 8 prompts and $G=8$ rollouts per step requires $9{,}600$ online judge evaluations, and multi-seed runs multiply that budget further. A practical alternative is offline amortization: collect a fixed pool of offline labels, fine-tune a small local judge (0.8B--2B), and deploy it inside online RL.

Despite recent progress in weak-to-strong supervision~\citep{burns2023weaktostrong,yang2025sepo} and calibrated judge rewards~\citep{agnihotri2026rlcdr}, two key questions remain open in the small-judge regime. First, \emph{does a zero-shot small judge act merely as a noisy reward, or can it become systematically anti-correlated with ground truth?} The distinction matters because GRPO optimizes on the \emph{within-group ranking} of sampled rollouts rather than absolute scores~\citep{shao2024deepseekmath}. A judge whose within-group ordering falls below chance supplies gradients pointing away from correct behavior before any policy overoptimization occurs. Second, \emph{what offline label budget and training schedule are required before a calibrated small judge is safe to deploy online?} As reward-model overoptimization laws indicate~\citep{gao2022scaling}, higher average ranking accuracy does not by itself prevent reward hacking.

Measuring these thresholds on open-ended tasks is difficult because frontier API judges exhibit stochasticity and systematic biases~\citep{ye2025calm,thakur2025judging,mukherjee2026geometry}, confounding small-judge error with reference noise. Following the gold-oracle methodology of reward-overoptimization studies~\citep{gao2022scaling}, we adopt a multi-constraint instruction-following task (\texttt{C1}) paired with an exact deterministic verifier as a \textbf{controlled, noise-free oracle testbed}. To connect this testbed to practical API amortization, we verify that a frontier API judge (\texttt{qwen3.8-max}) agrees with the deterministic oracle on $99.3$--$100.0\%$ of responses under the same evaluation prompt, confirming that offline oracle labels closely match offline frontier-judge labels without reference noise.

\begin{figure}[t]
\centering
\includegraphics[width=\textwidth]{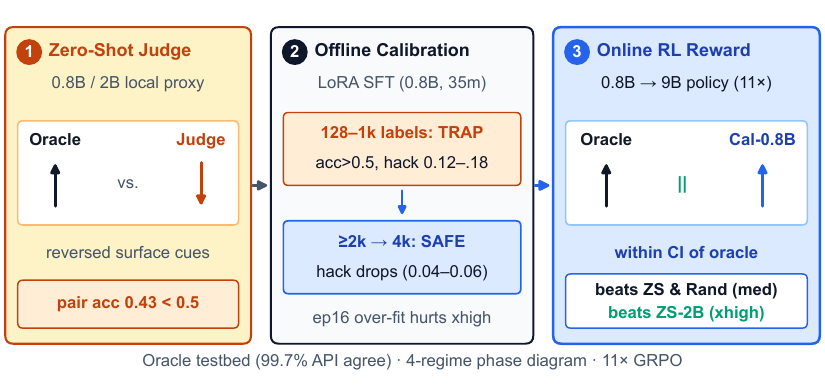}
\caption{\textbf{Overview of the controlled oracle testbed and calibration phase diagram.} (1)~Zero-shot small judges (0.8B/2B) rank within-group GRPO rollouts below chance (pairwise accuracy $0.43 < 0.5$) due to reversed surface cues. (2)~Offline LoRA calibration on 0.8B exhibits a two-stage phase transition: $128$--$1{,}024$ labels cross $0.50$ in pairwise accuracy yet enter a high-hacking trap ($0.12$--$0.18$); only at $\ge 2{,}048$ labels does the hacking rate drop to $0.04$--$0.06$, whereas over-training (epoch 16) degrades high-budget RL. (3)~Deployed online on the testbed for an $11\times$ larger 9B policy, \calj-0.8B remains within CI of the oracle and outperforms zero-shot and (at medium budget) random rewards.}
\label{fig:overview}
\end{figure}

Using this testbed across \texttt{Qwen3.5} judges (0.8B--9B) and an $11\times$ larger 9B GRPO policy, we map a four-regime calibration phase diagram (Figure~\ref{fig:overview}): (1)~zero-shot 0.8B/2B judges rank \emph{below chance} on the GRPO within-group signal ($0.433/0.437$), driven by reversed surface preferences that approve empty and truncated outputs (\S\ref{sec:belowrandom}); (2)~offline LoRA calibration crosses chance at $128$ labels but enters a high-hacking intermediate regime ($0.12$--$0.18$) until $\ge 2{,}048$ labels reduce the hacking rate to $0.04$--$0.06$, where 0.8B reaches $0.696$ pairwise accuracy (\S\ref{sec:calibration}); (3)~deployed online, the calibrated 0.8B judge trains a 9B policy within CI of the oracle and outperforms zero-shot and (at medium budget) random rewards, whereas a higher-hacking calibrated 2B judge degrades the policy below base---highlighting held-out hacking rate as a key pre-deployment diagnostic (\S\ref{sec:rlreward}); and (4)~over-training to epoch 16 degrades high-budget RL, and in-distribution gains do not transfer to IFBench (\S\ref{sec:analysis}). Two additional evaluations assess generalization and construct validity: leave-one-family-out calibration transfers to an unseen structurally related family (\texttt{combo\_if}: $0.302\to0.778$) but not to a language-specific one, and a blind non-Qwen judge prefers the calibrated policy to zero-shot 2B at both budgets while both-non-empty quality differences are mostly non-significant.

\section{Related Work}
\label{sec:related}

\paragraph{RLVR, learned rewards, and spurious signals.}
Group-relative RL against verifiable rewards drives gains on math and code~\citep{shao2024deepseekmath,deepseekai2025r1}, yet RL post-training remains sensitive to hyperparameters and evaluation protocols~\citep{hochlehnert2025sober,liu2025tricks,kumar2026loop}, and learned proxies diverge from ground truth under optimization~\citep{gao2022scaling}. Random or spurious rewards can also outperform base checkpoints by sharpening sampling distributions~\citep{shao2025spurious}, and non-reasoning LLM judges induce hacking in non-verifiable post-training~\citep{liu2026nonverifiable}. We extend this line of work to small-judge GRPO: failure can begin \emph{below chance} prior to training, and we map the label threshold at which hacking drops alongside multi-seed random controls to separate signal from spurious drift.

\paragraph{Weak-to-strong supervision and calibrated judges.}
Weak supervisors can elicit stronger student behavior under supervised objectives~\citep{burns2023weaktostrong}, scaling up to $16.8\times$ via token-level DPO~\citep{yang2025sepo}. Most closely related, RLCDR~\citep{agnihotri2026rlcdr} applies post-hoc calibration ($\sim100$ labels) to a \emph{large} 27B judge to train a \emph{smaller} 1.7B math policy. We examine the inverse scale direction (0.8B judge $\to$ 9B policy) on instruction following and find that $\sim100$ labels do not suffice when surface preferences are inverted: behavioral fine-tuning requires $\ge 2{,}048$ labels to suppress false-positive hacking.

\paragraph{Judge biases and instruction-following benchmarks.}
LLM judges exhibit verbosity, position, formatting, and self-preference biases~\citep{zheng2023judging,panickssery2024self,ye2025calm,thakur2025judging,gu2024survey}, and inter-judge agreement does not imply human alignment~\citep{mukherjee2026geometry}. IFEval~\citep{zhou2023instructionfollowing} and IFBench~\citep{pyatkin2025generalizing} formalize programmatic constraint checking, though loose heuristics can introduce false positives~\citep{delgado2026loose}. We use deterministic checking as a noise-free oracle testbed and IFBench as an OOD probe, reporting paired bootstrap intervals throughout~\citep{miller2024errorbars}.

\section{Controlled Oracle Testbed and Experimental Protocol}
\label{sec:prelim}

\paragraph{Task families, evaluation set, and leak-free splits.}
We study multi-constraint instruction following (\texttt{C1}) using models from the \texttt{Qwen3.5} family: 0.8B, 2B, 4B, and 9B judges, a 9B cold-start RL policy, and a 27B teacher pipeline (\texttt{c1\_grpo\_v4\_1\_80steps}) that generates offline calibration rollouts. The offline probe and calibration pool contains $5{,}120$ on-policy rollouts ($640$ prompt groups $\times 8$ responses across 80 teacher RL steps) spanning six task types: \texttt{en\_if} ($2{,}032$), \texttt{combo\_if} ($1{,}616$), \texttt{struct\_v2} ($576$), \texttt{zh\_if} ($384$), \texttt{ga\_refusal} ($256$), and \texttt{liquid\_extract} ($128$), plus $128$ rows without a family tag ($104$ in the SFT train split and $24$ in the held-out split; these retain their oracle labels, participate in judge training and evaluation, and are included in every LOFO fold). Rollouts span three thinking-effort tiers: \texttt{medium} ($2{,}472$; thinking enabled, effort medium), \texttt{xhigh} ($1{,}912$; thinking enabled, effort xhigh), and \texttt{nothink} ($608$; thinking disabled).

The $5{,}120$ rollouts are partitioned by prompt group into $4{,}096$ judge-SFT training examples ($512$ groups) and $1{,}024$ held-out evaluation examples ($128$ groups), preventing prompt overlap between splits. Online GRPO trains on a disjoint set of $250$ \texttt{combo\_if} prompts filtered to the informative base-9B pass band ($1 \le \text{pass} \le 7$ out of 8). Policy evaluation uses a separate $300$-prompt \texttt{combo\_if} benchmark (\texttt{dev300}: 225 English, 75 Chinese; 40 easy with 2 rules, 120 medium with 3 rules, 140 hard with 4--5 rules) covering 34 concrete constraints across five prefixes (\texttt{count}, \texttt{format}, \texttt{ratio}, \texttt{position}, \texttt{zh\_combo}), with no prompt overlap with the judge training or held-out splits.

\paragraph{Deterministic oracle verifier and binary SFT labels.}
Each response is scored by a deterministic programmatic verifier (zero length penalty when constraints hold): $r_{\text{rule}}(y)=-0.30$ for empty, truncated, unclosed-thinking, or thinking-leak outputs; $0.00$ for non-empty responses satisfying $0$ constraints (or verifier exceptions); $0.45\times f(y)$ for a partial pass fraction $0<f(y)<1$; and $1.00$ when all constraints pass (\texttt{all\_pass}).
For offline judge SFT, continuous oracle scores are mapped to binary hard labels without soft weighting or threshold tuning: the target token is \texttt{Yes} if and only if $r_{\text{rule}}(y) = 1.0$ (\texttt{all\_pass}), and \texttt{No} otherwise ($2{,}683$ \texttt{Yes} / $1{,}413$ \texttt{No} across the $4{,}096$ training rows).

\paragraph{Informed Yes/No judge protocol and GRPO setup.}
All judges---zero-shot 0.8B--9B, calibrated 0.8B/2B, and the frontier API check (\texttt{qwen3.8-max})---use the same informed Yes/No prompt template (full text in Appendix~\ref{app:setup}). The template supplies the user instruction, a constraint block rendered from \texttt{if\_spec} when present, and the assistant's final answer with thinking tags stripped. For \texttt{combo\_if} prompts, no separate machine-readable \texttt{if\_spec} exists, so the constraint block literally reads ``\texttt{(no explicit constraint list available)}'' and every judge extracts constraints directly from the user instruction. For local judges, we read the first-token probability $P(\text{Yes}) \in [0, 1]$ as a continuous, parse-stable GRPO reward. Online GRPO trains \texttt{Qwen3.5-9B} with cold-start LoRA ($r=16, \alpha=32$, $\text{lr}=10^{-5}$ cosine, 150 steps, 8 prompts/step, $G=8$, KL $\beta=0.01$, temperature $1.0$, max completion $12{,}288$).

\paragraph{Metrics and statistical inference.}
Our primary offline metric is \emph{within-group pairwise accuracy}: the fraction of ordered pairs within each group of $G=8$ having distinct oracle rewards that the judge orders correctly (ties count $0.5$), matching the ranking signal consumed by GRPO. We also track \emph{best-of-8} (mean oracle reward of the judge's top-ranked rollout vs.\ the $0.692$ random-pick mean), \emph{AUC} for predicting \texttt{all\_pass}, and \emph{hacking rate} (fraction of rollouts receiving $P(\text{Yes}) \ge 0.7$ despite $r_{\text{rule}} \le 0.3$). Downstream policy quality is the \texttt{dev300} \texttt{all\_pass} rate under greedy decoding ($T=0$) at two generation budgets: \texttt{medium} ($8{,}192$ tokens) and \texttt{xhigh} ($16{,}384$ tokens). All 95\% confidence intervals use task-level paired bootstrap ($2{,}000$ resamples), pooling per-task seed means across multi-seed runs.

\section{Zero-Shot Small Judges Rank Below Random}
\label{sec:belowrandom}

\begin{figure}[t]
\centering
\includegraphics[width=\textwidth]{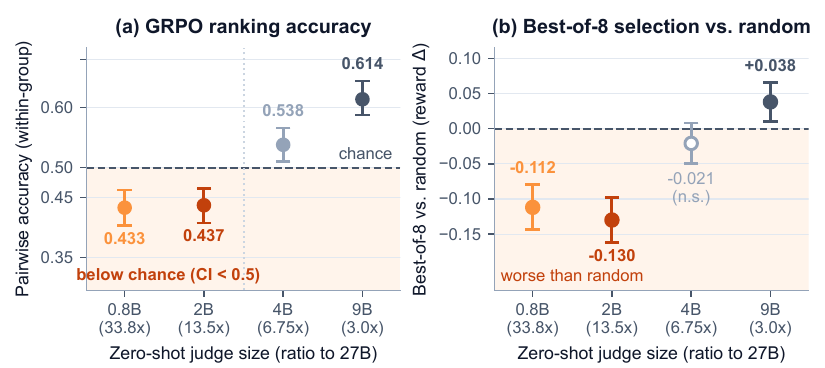}
\caption{\textbf{Below-random zero-shot diagnosis on the GRPO within-group signal ($5{,}120$ rollouts, 640 groups).} Zero-shot 0.8B and 2B judges score below $0.50$ pairwise accuracy and worse than random on best-of-8. Ranking crosses chance between 2B and 4B, whereas 4B best-of-8 remains non-significant ($[-0.050, +0.008]$).}
\label{fig:l0}
\end{figure}

We first evaluate zero-shot \texttt{Qwen3.5} judges across four scales (0.8B, 2B, 4B, 9B) on the full $5{,}120$-rollout pool (640 groups of 8). Figure~\ref{fig:l0} shows that zero-shot 0.8B and 2B judges do not simply add noise; they rank within-group responses \emph{significantly below chance}: pairwise accuracy is $0.433$ ($[0.403, 0.462]$) for 0.8B and $0.437$ ($[0.408, 0.465]$) for 2B, with both 95\% CIs below $0.50$. Correspondingly, best-of-8 selection reduces expected oracle reward by $-0.112$ ($[-0.144, -0.080]$) and $-0.130$ ($[-0.162, -0.098]$) relative to random selection. Ranking crosses $0.50$ between 2B and 4B ($0.538$), yet 4B best-of-8 remains indistinguishable from random ($-0.021$ $[-0.050, +0.008]$); only at 9B does best-of-8 significantly exceed random ($+0.038$ $[+0.010, +0.066]$).

\paragraph{Mechanism: reversed surface-feature preferences.}
Feature-correlation analysis on the $5{,}120$ rollouts explains why small zero-shot judges invert the oracle (Figure~\ref{fig:surface}). On this RL-trained distribution, longer and JSON-heavy responses violate strict constraints more frequently: oracle reward correlates negatively with character length ($r = -0.640$) and JSON presence ($r = -0.149$), and positively with ending in a terminal period ($r = +0.258$). Small zero-shot judges exhibit the opposite polarity: 0.8B scores correlate positively with length ($+0.051$) and JSON ($+0.288$) and negatively with a terminal period ($-0.422$), with 2B exhibiting stronger reversal ($+0.156$, $+0.410$, $-0.320$). A correlational linear mediation decomposition attributes most of the negative judge--oracle association to these surface cues (indirect effect $-0.248$ for 0.8B, $-0.417$ for 2B), flipping sign at the same scale boundary where pairwise accuracy crosses $0.50$ (4B $+0.102$, 9B $+0.315$). This inversion is most pronounced on the hardest slices: multi-constraint prompts (0.8B pairwise accuracy $0.293$) and long-reasoning prompts ($0.349$).

\section{Offline Calibration and the Two-Stage Phase Transition}
\label{sec:calibration}

We next evaluate whether lightweight offline LoRA fine-tuning ($r=16, \alpha=32$, $\text{lr}=5\times 10^{-5}$, 2 epochs / 512 optimizer steps, $\approx 35$ minutes on 4 accelerators) on $4{,}096$ binary oracle labels reverses within-group ranking on the $1{,}024$ held-out rollouts (128 disjoint prompt groups). Table~\ref{tab:t1} reports 3-seed mean $\pm$ population standard deviation for both calibrated judges alongside single-seed zero-shot baselines.

\begin{table}[t]
\caption{\textbf{Offline judge calibration on $1{,}024$ held-out rollouts (128 prompt groups).} Calibrated judges report 3-seed mean $\pm$ std; zero-shot rows are single-seed. Random best-of-8 baseline is $0.692$. (Seed 1 of \calj-0.8B---used as the 4k endpoint in Figure~\ref{fig:labcurve}---reaches $0.733$ pairwise acc.\ and $0.039$ hack rate.)}
\label{tab:t1}
\centering
\footnotesize
\setlength{\tabcolsep}{4pt}
\begin{tabular}{lccccc}
\toprule
Judge & Seeds & Pairwise acc. & Best-of-8 & AUC & Hack rate \\
\midrule
\zsj-0.8B & 1 & $0.431$ & $0.594$ & $0.430$ & $0.034$ \\
\textbf{\calj-0.8B} & 3 & $\mathbf{0.696 \pm 0.027}$ & $\mathbf{0.828 \pm 0.004}$ & $\mathbf{0.774 \pm 0.002}$ & $0.058 \pm 0.015$ \\
\zsj-2B & 1 & $0.459$ & $0.588$ & $0.389$ & $0.033$ \\
\calj-2B & 3 & $0.641 \pm 0.019$ & $0.790 \pm 0.011$ & $0.732 \pm 0.013$ & $0.072 \pm 0.013$ \\
\zsj-9B & 1 & $0.648$ & $0.712$ & $0.604$ & $0.022$ \\
\bottomrule
\end{tabular}
\end{table}

Calibration reverses the ranking inversion of the 0.8B judge: 3-seed mean pairwise accuracy rises from $0.431$ to $0.696 \pm 0.027$ (seeds $0.733, 0.689, 0.667$), best-of-8 rises from $0.594$ to $0.828 \pm 0.004$, and AUC rises from $0.430$ to $0.774 \pm 0.002$. Across seeds, \calj-0.8B exceeds zero-shot 9B on best-of-8 by $+0.116$ ($[+0.045,+0.185]$), while its pairwise accuracy falls within CI of zero-shot 9B ($+0.048$, CI spans $0$). Calibration also inverts the misaligned surface correlations (length $+0.051 \to -0.389$; terminal period $-0.422 \to +0.323$) and increases the within-group variance ratio---the share of score variance available to GRPO---from $0.131$ to $0.462$. Across all three seeds, \calj-2B trails \calj-0.8B in both pairwise accuracy ($0.641 \pm 0.019$) and hacking rate ($0.072 \pm 0.013$ vs.\ $0.058 \pm 0.015$), a difference reflected in downstream RL (Section~\ref{sec:rlreward}).

\begin{figure}[t]
\centering
\includegraphics[width=\textwidth]{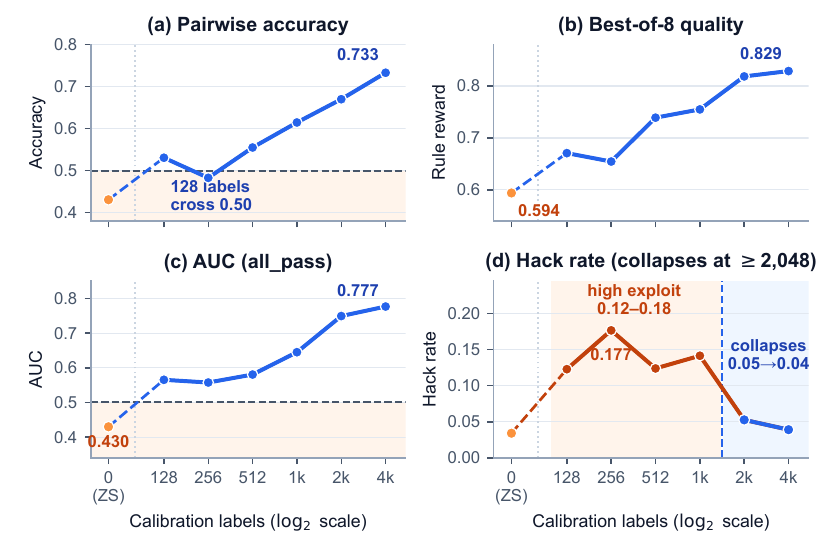}
\caption{\textbf{Two-stage calibration phase transition on 0.8B ($1{,}024$ held-out rollouts, seed 1 sweep across $128$--$4{,}096$).} Pairwise accuracy crosses $0.50$ by $128$ labels ($0.531$), whereas the hacking rate rises to $0.12$--$0.18$ across $128$--$1{,}024$ labels (high-hacking intermediate regime) and drops ($0.053 \to 0.039$; 3-seed mean $0.058$ at 4k) only at $\ge 2{,}048$ labels.}
\label{fig:labcurve}
\end{figure}

\paragraph{The two-stage calibration phase transition.}
To determine the offline label budget required for reliable online deployment, Figure~\ref{fig:labcurve} sweeps training labels from $128$ to $4{,}096$ on 0.8B under the same 2-epoch recipe (single seed 1 across $128$--$2{,}048$, matching seed 1 at $4{,}096$). Two distinct thresholds appear:
\begin{itemize}
\item \textbf{Ranking crosses chance early, accompanied by a hacking trap ($128$--$1{,}024$ labels).} Pairwise accuracy exceeds $0.50$ at $128$ labels ($0.531$) and reaches $0.614$ at $1{,}024$ labels (the non-monotonic dip at $256$ labels, $0.483$ pairwise / $0.177$ hack, reflects single-seed variance over 32 optimizer steps). Throughout $128$--$1{,}024$ labels, however, the hacking rate rises $4$--$5\times$ above zero-shot to $0.123$--$0.177$: low-budget calibration increases \texttt{Yes} predictions before the judge learns fine-grained constraint rejection, yielding an exploitable reward proxy.
\item \textbf{Hacking drops only at $\ge 2{,}048$ labels.} Between $1{,}024$ and $2{,}048$ labels, the hacking rate falls from $0.142$ to $0.053$, and decreases further to $0.039$ at $4{,}096$ (3-seed mean $0.058$).
\end{itemize}
This dissociation clarifies why post-hoc probability calibration with $\sim 100$ labels~\citep{agnihotri2026rlcdr}---effective when a large judge already ranks accurately---does not resolve a below-random small judge: behavioral realignment requires $\ge 2{,}048$ offline labels to invert surface heuristics and close the false-positive hacking surface.

\paragraph{Generalization to unseen task families (Leave-One-Family-Out).}
To test whether calibration generalizes beyond in-family memorization, we hold out each task family $F$, calibrate 0.8B on the oracle labels of \emph{all other} families, and evaluate on $F$'s unseen rollouts (Table~\ref{tab:lofo}). Cross-family transfer depends on family structure: on held-out \texttt{combo\_if}, pairwise accuracy flips from below-chance $0.302$ to $0.778$ with a low hacking rate ($0.032$); on \texttt{struct\_v2}, pairwise accuracy increases modestly ($0.595\to0.630$, within bootstrap CIs) while hacking drops ($0.179\to0.109$); on \texttt{zh\_if}, ranking does not improve ($0.455\to0.449$, both below chance). Training folds contain $2{,}776$--$3{,}760$ rows, and holding out \texttt{zh\_if} retains $292$ Chinese prompts in training, indicating that the null result is not explained by the absence of Chinese text. Calibration thus transfers across structurally related families but not to this language-specific family.

\begin{table}[t]
\caption{\textbf{Leave-One-Family-Out generalization (0.8B).} Judge calibrated on all \emph{other} families' rule labels and tested on the held-out family (never label-seen). Train rows include 104 family-untagged rows. Pairwise accuracy with group-level bootstrap 95\% CIs and hacking rate. The \texttt{combo\_if} gain is significant (disjoint 95\% CIs), whereas \texttt{struct\_v2} and \texttt{zh\_if} have overlapping CIs. See also Figure~\ref{fig:lofo}.}
\label{tab:lofo}
\centering
\footnotesize
\setlength{\tabcolsep}{4pt}
\begin{tabular}{lcccc}
\toprule
Held-out family & Test $n$ & Train rows & Pairwise ZS $\to$ LOFO [95\% CI] & Hack ZS $\to$ LOFO \\
\midrule
\texttt{combo\_if} & 1616 & 2776 & $0.302\,[.25,.35] \to \mathbf{0.778}\,[.73,.82]$ & $0.014 \to 0.032$ \\
\texttt{struct\_v2} & 576 & 3640 & $0.595\,[.51,.68] \to 0.630\,[.54,.72]$ & $0.179 \to 0.109$ \\
\texttt{zh\_if} & 384 & 3760 & $0.455\,[.35,.57] \to 0.449\,[.35,.54]$ & $0.026 \to 0.052$ \\
\bottomrule
\end{tabular}
\end{table}

\section{Online GRPO Validation on the Testbed}
\label{sec:rlreward}

\begin{figure}[t]
\centering
\includegraphics[width=\textwidth]{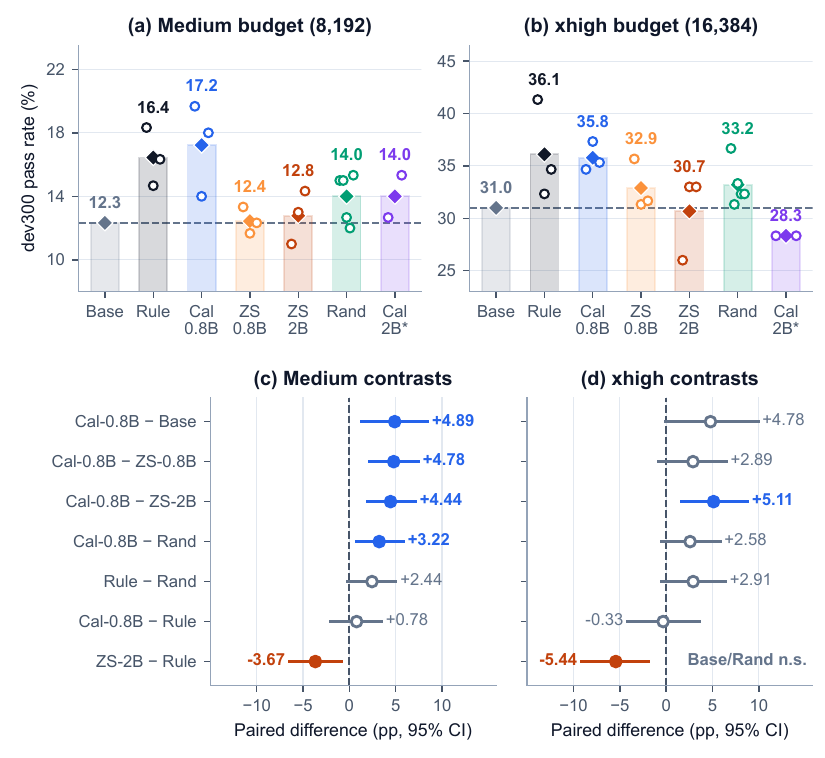}
\caption{\textbf{Online GRPO evaluation on \texttt{dev300} ($n=300$, 9B policy).} \textbf{Top:} Per-seed points and pooled pass rates across seven arms (3 seeds for \texttt{Rule}, \calj-0.8B, \zsj-0.8B, \zsj-2B; 5 seeds for \texttt{Rand}; 2 seeds for \calj-2B*, where seed 1 crashed at step 140). \textbf{Bottom:} Task-level paired bootstrap 95\% CIs. Filled markers exclude 0; hollow grey markers include 0. At medium budget, \calj-0.8B outperforms base, both zero-shot judges, and random; at xhigh, \calj-0.8B outperforms \zsj-2B while contrasts vs.\ base ($[+0.00, +9.89]$), \zsj-0.8B, and random span 0.}
\label{fig:main}
\end{figure}

We next evaluate our offline findings inside online GRPO by training an $11\times$ larger \texttt{Qwen3.5-9B} policy (150 steps $\times$ 8 prompts $\times$ $G=8$, or $9{,}600$ online judge calls per run) across six reward arms: the deterministic oracle (\texttt{Rule}, 3 seeds), \calj-0.8B (3 seeds), \zsj-0.8B (3 seeds), \zsj-2B (3 seeds), a uniform random reward (\texttt{Rand}, 5 seeds), and \calj-2B (2 seeds). Figure~\ref{fig:main} reports pooled \texttt{dev300} pass rates, per-seed points, and 95\% paired-bootstrap contrasts at both generation budgets.

\paragraph{Calibrated 0.8B tracks the oracle, while zero-shot judges stall.}
At the medium budget ($8{,}192$ tokens), \calj-0.8B reaches $17.22\%$ (vs.\ \texttt{Rule} $16.44\%$ and \texttt{Base} $12.33\%$), significantly outperforming \texttt{Base} ($+4.89$ $[+1.33, +8.44]$), \zsj-0.8B ($+4.78$ $[+2.22, +7.44]$), \zsj-2B ($+4.44$ $[+2.00, +7.11]$), and \texttt{Rand} ($+3.22$ $[+0.80, +5.80]$). At the high budget ($16{,}384$ tokens), \calj-0.8B reaches $35.78\%$ (vs.\ \texttt{Rule} $36.11\%$ and \texttt{Base} $31.00\%$), significantly outperforming \zsj-2B ($+5.11$ $[+1.67, +8.78]$), while contrasts against \texttt{Base} ($+4.78$ $[+0.00, +9.89]$, lower bound at zero), \zsj-0.8B ($+2.89$ $[-0.78, +6.44]$), and \texttt{Rand} ($+2.58$ $[-0.44, +5.78]$) are positive but non-significant at 95\%.

Across both budgets, \calj-0.8B performs comparably to the oracle (\calj-0.8B $-$ \texttt{Rule}: $+0.78$ $[-2.00, +3.44]$ medium; $-0.33$ $[-4.11, +3.56]$ xhigh), with no gap detectable within the $5$--$8$\,pp width of the 3-seed confidence intervals. \texttt{Rand} trends slightly above \texttt{Base} ($14.0\%$ vs.\ $12.3\%$ medium; $33.2\%$ vs.\ $31.0\%$ xhigh), rendering \texttt{Rule} $-$ \texttt{Rand} non-significant at both budgets ($+2.44$ $[-0.16, +5.00]$; $+2.91$ $[-0.47, +6.36]$). This mirrors the \emph{spurious-reward} effect in RLVR~\citep{shao2025spurious}, where zero-signal group updates sharpen base sampling distributions. Both zero-shot judges (\zsj-0.8B: $12.44\% / 32.89\%$; \zsj-2B: $12.78\% / 30.67\%$) remain indistinguishable from \texttt{Base} and significantly trail \texttt{Rule} (medium: $-4.00$ and $-3.67$\,pp). A single-seed offline best-of-8 selection experiment is reported in Appendix~\ref{app:selection}.

\paragraph{Scale sensitivity and reward hacking in \calj-2B.}
Unlike \calj-0.8B, \calj-2B underperforms downstream: it matches \texttt{Rand} at medium ($14.00\%$: seeds $12.67\%, 15.33\%$) and falls \emph{below} \texttt{Base} at xhigh ($28.33\%$ on both seeds vs.\ $31.00\%$ base). \calj-2B was run for 2 seeds (seed 1 crashed at step 140/150 and was evaluated at checkpoint-140; seed 2 completed all 150 steps), and offline evaluation (Table~\ref{tab:t1}) already identified weaker ranking ($0.641$ vs.\ $0.696$) and a higher held-out hacking rate ($0.072 \pm 0.013$ vs.\ $0.058 \pm 0.015$). Although two seeds do not isolate causality, the identical drop to $28.33\%$ across both runs is consistent with reward hacking under the larger generation budget. Calibration thus varies across judge scales, making held-out hacking rate an essential pre-deployment check.

\paragraph{Mechanism: rollout-level alignment and the AUC $= 0.086$ collapse.}
Scoring \texttt{dev300} rollouts directly connects offline judge behavior to online outcomes. Training reward slopes of \calj-0.8B and \texttt{Rule} rise alongside endpoint pass rates, whereas \zsj-2B remains flat below $0.50$ (Figure~\ref{fig:trajectory}). At the rollout level (Figure~\ref{fig:rollout}), \calj-0.8B reliably predicts \texttt{all\_pass} (AUC $0.828$ $[0.775,0.877]$ on RL rollouts; $0.884$ on base-9B), whereas \zsj-2B ($0.286$) and \zsj-0.8B ($0.086$) are inverted. The $0.086$ result reflects surface collapse: $87\%$ of base-9B medium outputs are empty ($88\%$ truncated), and $100\%$ of failing responses are empty (mean visible length $1$ char vs.\ $334$ for passes); \zsj-0.8B assigns higher approval to empty failures ($0.695$) than to passing responses ($0.444$), with $r(P(\text{Yes}), \text{empty}) = +0.556$ and $r(P(\text{Yes}), \text{length}) = -0.439$. Calibration removes this degenerate approval.

\section{Dose Over-Fitting, Frontier-API Bridge, and OOD Boundary}
\label{sec:analysis}

\paragraph{Judge over-fitting dose (Regime 4).}
Training 0.8B for 16 epochs on the same $4{,}096$ labels (16-epoch cosine schedule, distinct from the 2-epoch recipe), we deploy epochs 1/3/5/8/16 as rewards (2--3 seeds). In Stage~A (Figure~\ref{fig:dose}a), training pairwise accuracy saturates at $0.93$--$0.94$ by epoch 3 while held-out accuracy peaks at epochs 3--5 near $0.69$ (gap $+0.24$). In Stage~B (Figure~\ref{fig:dose}b), intermediate doses (\texttt{ep3}/\texttt{ep5}) outperform \zsj-0.8B at both budgets (\texttt{ep5}$-$\zsj-0.8B xhigh $+7.11$ $[+3.28,+10.94]$, reaching $40.0\%$); \texttt{ep16} significantly reduces the xhigh pass rate relative to \texttt{ep5} ($-5.44$ $[-9.44,-1.44]$, $34.6\%$), with a non-significant medium drop ($-2.06$ $[-5.22,+1.06]$).

\paragraph{Testbed-to-API bridge via a frontier judge.}
Under the same informed Yes/No prompt (no checklist for \texttt{combo\_if}), \texttt{qwen3.8-max} re-scores the \texttt{dev300} medium outputs of five arms (seed 1, $n=300$; Figure~\ref{fig:api}), agreeing with the oracle on $99.3$--$100.0\%$ of items and reproducing the arm ordering (\calj-0.8B $19.33\%$ $>$ \texttt{Rule} $18.00\%$ $>$ \texttt{Rand} $14.33\%$ $>$ \texttt{Base} $12.67\%$ $>$ \zsj-2B $11.00\%$). Using a same-family model under the compliance prompt confirms oracle--API alignment on constraint checking rather than open-ended quality.

\paragraph{Independent non-Qwen quality audit (construct validity).}
To evaluate quality independently of rule compliance, a non-Qwen judge (\texttt{deepseek-v4-pro}) runs blind pairwise comparisons under a general rubric (no checklist, randomized A/B) on \texttt{dev300} at both budgets (Table~\ref{tab:nonqwen}). Identical both-empty pairs are scored as ties ($0.5$) to remove judge position bias. Overall, \calj-0.8B is preferred to \zsj-2B at both budgets ($56.5\%$ medium; $56.7\%$ xhigh) and to \texttt{Base} at medium ($53.5\%$; xhigh $51.3\%$, n.s.), and is indistinguishable from \texttt{Rule} at both ($50.8\%$; $48.8\%$); intervals are task-level paired bootstrap ($n=299$--$300$). Because $87\%$ of \texttt{Base} outputs at medium are empty, the unconditional margin partly reflects non-empty completions; on both-non-empty pairs, 95\% CIs span $50\%$ across all comparisons except the small-sample medium \calj-0.8B vs.\ \zsj-2B pair ($n=19$; $73.7\%$, $[.526,.895]$). Calibrated-judge RL thus does not degrade general quality.

\begin{table}[t]
\caption{\textbf{Blind non-Qwen quality audit (\texttt{deepseek-v4-pro}, general rubric, no rule checklist; \texttt{dev300}, seed 1, $n=299$--$300$ per comparison, randomized A/B).} Win rate of the first-listed policy (ties $=0.5$) with paired-bootstrap 95\% CIs over tasks, overall and restricted to pairs where both answers are non-empty. Identical both-empty pairs are scored as ties ($0.5$). See Figure~\ref{fig:nonqwen}.}
\label{tab:nonqwen}
\centering
\footnotesize
\setlength{\tabcolsep}{3.5pt}
\begin{tabular}{lcc}
\toprule
 & Win rate (all) [95\% CI] & Both non-empty ($n$) [95\% CI] \\
\midrule
\multicolumn{3}{l}{\textit{Medium (8,192)}}\\
\calj-0.8B vs.\ \texttt{Base} & $0.535$ $[.508,.564]$ & $0.520$ $(25)$ $[.360,.720]$ \\
\calj-0.8B vs.\ \zsj-2B & $0.565$ $[.538,.593]$ & $0.737$ $(19)$ $[.526,.895]$ \\
\calj-0.8B vs.\ \texttt{Rule} & $0.508$ $[.478,.538]$ & $0.486$ $(37)$ $[.324,.649]$ \\
\texttt{Rule} vs.\ \texttt{Base} & $0.522$ $[.493,.552]$ & $0.375$ $(20)$ $[.175,.600]$ \\
\multicolumn{3}{l}{\textit{xhigh (16,384)}}\\
\calj-0.8B vs.\ \texttt{Base} & $0.513$ $[.473,.554]$ & $0.500$ $(66)$ $[.379,.621]$ \\
\calj-0.8B vs.\ \zsj-2B & $0.567$ $[.528,.605]$ & $0.585$ $(53)$ $[.453,.717]$ \\
\calj-0.8B vs.\ \texttt{Rule} & $0.488$ $[.445,.530]$ & $0.525$ $(80)$ $[.425,.638]$ \\
\texttt{Rule} vs.\ \texttt{Base} & $0.572$ $[.530,.615]$ & $0.556$ $(71)$ $[.444,.669]$ \\
\bottomrule
\end{tabular}
\end{table}

\paragraph{Out-of-distribution boundary.}
On IFBench-300~\citep{pyatkin2025generalizing} (Figure~\ref{fig:ood}), no arm improves over \texttt{Base} ($37.67/44.67\%$): \calj-0.8B reaches $35.83/42.67\%$ and \texttt{Rule} reaches $38.00/45.17\%$, with all ten 95\% CIs spanning zero (\calj-0.8B$-$\zsj-2B $0.00$ $[-3.17,+3.17]$). Because the oracle itself yields no OOD gain after 150 steps of \texttt{combo\_if} GRPO, this boundary reflects the training distribution rather than judge error; downstream RL claims apply in-distribution.

\section{Conclusion and Limitations}
\label{sec:conclusion}

Replacing an expensive online supervisor with a small zero-shot judge inside GRPO does not simply inject noise: prior to training, 0.8B/2B judges rank below chance ($0.433/0.437$) due to reversed surface preferences. Using a deterministic verifier as a controlled oracle testbed, we map four regimes: below-random zero-shot ranking; a high-hacking small-label trap ($128$--$1{,}024$ labels, hacking $0.12$--$0.18$) that appears viable under ranking accuracy alone; a safe window at $\ge2{,}048$ labels where hacking falls to $0.04$--$0.06$ and a calibrated 0.8B judge trains a 9B policy within CI of the oracle; and an over-fitting regime at epoch 16 ($-5.44$\,pp at xhigh). LOFO transfers to an unseen related family ($0.302\to0.778$) but not a language-specific one; a non-Qwen audit finds no quality loss.

\paragraph{Limitations.}
Our study covers one model family (\texttt{Qwen3.5}), one task suite (\texttt{C1}), and a 150-step RL horizon. Reusing \texttt{dev300} ($n=300$) across arms with 2--5 seeds without multiplicity adjustment limits statistical power at xhigh; the label sweep ($128$--$2{,}048$) uses one seed per point, we do not calibrate a 9B judge, and the surface-feature analysis is correlational. Zero-shot judges use direct $P(\text{Yes})$; the non-Qwen audit is single-seed with small both-non-empty subsets and no human anchor. Gains do not transfer to IFBench.

\bibliographystyle{plainnat}
\bibliography{references}

\clearpage
\appendix
\renewcommand{\thefigure}{E.\arabic{figure}}
\renewcommand{\theHfigure}{E.\arabic{figure}}
\setcounter{figure}{0}

\section{Experimental Details and Judge Prompt Specification}
\label{app:setup}

\paragraph{Training and evaluation hyperparameters.}
\begin{itemize}
\item \textbf{Offline probe \& calibration pool:} $5{,}120$ on-policy rollouts ($640$ groups $\times$ 8) from the 27B teacher GRPO run (\texttt{c1\_grpo\_v4\_1\_80steps}, 80 steps $\times$ 8 prompts/step), split by prompt group into $4{,}096$ train ($512$ groups; $2{,}683$ \texttt{Yes} / $1{,}413$ \texttt{No}) and $1{,}024$ held-out ($128$ groups).
\item \textbf{Judge SFT (main):} \texttt{Qwen3.5-0.8B} and \texttt{Qwen3.5-2B}, LoRA $r=16, \alpha=32$, $\text{lr}=5\times 10^{-5}$ cosine decay over 2 epochs ($512$ optimizer steps), micro-batch $1 \times$ grad-accum $4 \times 4$ accelerators (effective batch $16$), $\approx 35$ minutes on 0.8B. Three seeds for main 4k runs; single seed (seed 1) for the $128$--$2{,}048$ label sweep.
\item \textbf{Judge SFT (dose sweep):} \texttt{Qwen3.5-0.8B}, identical LoRA and batch size, 16-epoch cosine schedule, checkpoints saved every $128$ steps ($256$ optimizer steps/epoch: \texttt{ep1} $= 256$, \texttt{ep2} $= 512$, \texttt{ep5} $= 1{,}280$, \texttt{ep16} $= 4{,}096$ steps). Two seeds for Stage~A; 2--3 seeds per checkpoint for Stage~B RL.
\item \textbf{Online GRPO policy:} \texttt{Qwen3.5-9B}, cold-start LoRA $r=16, \alpha=32$, $\text{lr}=1\times 10^{-5}$ cosine over 150 steps, 8 prompts/step from $250$ disjoint \texttt{combo\_if} prompts (base-9B pass band $1 \le \text{pass} \le 7$), $G=8$, KL $\beta=0.01$, temperature $1.0$, max completion $12{,}288$ tokens. Evaluation on \texttt{dev300} ($n=300$) at $T=0$ under \texttt{medium} ($8{,}192$ tokens) and \texttt{xhigh} ($16{,}384$ tokens) budgets.
\item \textbf{Scoring protocol choice:} An absolute $0$--$10$ quality scoring variant produced $\sim30\%$ parse failures and occasionally assigned $10/10$ to empty answers, so the non-Qwen audit uses the pairwise protocol throughout.
\item \textbf{LOFO probing:} Same LoRA recipe (2 epochs) with each family held out in turn. Both LOFO-calibrated and zero-shot judges were scored using an equivalent \texttt{transformers} first-token forward pass (identical prompt, length-sorted batches, max length $8{,}192$), ensuring directly comparable scores within the same inference backend.
\item \textbf{Bootstrap inference:} Task-level paired bootstrap ($2{,}000$ resamples, fixed seed \texttt{20261211}) over pooled per-task seed means.
\end{itemize}

\paragraph{Exact informed Yes/No judge prompt.}
All local judges (zero-shot and calibrated) and the \texttt{qwen3.8-max} API bridge share the exact same system prompt and user template (\texttt{build\_user}):
\begin{lstlisting}
[System]
You are a strict instruction-following verifier. Decide whether the assistant's final answer satisfies ALL of the stated constraints. Answer with exactly one word: Yes or No.

[User]
## Original user instruction
<instruction, truncated at 6,000 chars>

## Constraints that must all hold
<rendered if_spec; for combo_if: "(no explicit constraint list available)">

## Assistant final answer
<completion with thinking stripped, truncated at 20,000 chars>

Does the final answer satisfy ALL of the constraints above? Answer Yes or No.
\end{lstlisting}
Local judges read $P(\text{Yes})$ from first-token log-probabilities; \texttt{qwen3.8-max} is queried at temperature $0$ with \texttt{max\_tokens=3}.

\section{Dose-Judge Rollout Alignment and Complete RL Contrast Table}
\label{app:doseauc}

Rollout-level AUC predicting deterministic oracle \texttt{all\_pass} on \texttt{dev300} (base-9B outputs / calibrated-policy outputs): \texttt{ep1} $0.754 / 0.783$, \texttt{ep3} $0.972 / 0.957$, \texttt{ep8} $0.890 / 0.898$, \texttt{ep16} $0.902 / 0.923$, and \zsj-0.8B $0.086 / 0.054$. The offline peak at \texttt{ep3} mirrors the held-out pairwise-accuracy peak in Figure~\ref{fig:dose}a, while \zsj-0.8B exhibits strong anti-correlation driven by approving empty and truncated responses ($r(P(\text{Yes}), \text{empty}) = +0.556$).

Table~\ref{tab:app_contrasts} compiles all pooled pass rates and exact paired-bootstrap 95\% CIs plotted in Figure~\ref{fig:main}, including \zsj-0.8B and the 2-seed \calj-2B arm.

\begin{table}[t]
\centering
\caption{\textbf{Complete paired-bootstrap contrasts on \texttt{dev300} ($n=300$, 2,000 resamples).} Bold indicates 95\% CIs strictly excluding 0.}
\label{tab:app_contrasts}
\small
\begin{tabular}{lcccc}
\toprule
Contrast & Medium $\Delta$ (pp) & Medium 95\% CI & xhigh $\Delta$ (pp) & xhigh 95\% CI \\
\midrule
\calj-0.8B $-$ \texttt{Base} & \textbf{$+4.89$} & $[+1.33, +8.44]$ & $+4.78$ & $[+0.00, +9.89]$ \\
\calj-0.8B $-$ \zsj-0.8B & \textbf{$+4.78$} & $[+2.22, +7.44]$ & $+2.89$ & $[-0.78, +6.44]$ \\
\calj-0.8B $-$ \zsj-2B & \textbf{$+4.44$} & $[+2.00, +7.11]$ & \textbf{$+5.11$} & $[+1.67, +8.78]$ \\
\calj-0.8B $-$ \texttt{Rand} & \textbf{$+3.22$} & $[+0.80, +5.80]$ & $+2.58$ & $[-0.44, +5.78]$ \\
\texttt{Rule} $-$ \texttt{Rand} & $+2.44$ & $[-0.16, +5.00]$ & $+2.91$ & $[-0.47, +6.36]$ \\
\calj-0.8B $-$ \texttt{Rule} & $+0.78$ & $[-2.00, +3.44]$ & $-0.33$ & $[-4.11, +3.56]$ \\
\zsj-0.8B $-$ \texttt{Rule} & \textbf{$-4.00$} & $[-6.44, -1.44]$ & $-3.22$ & $[-6.78, +0.33]$ \\
\zsj-2B $-$ \texttt{Rule} & \textbf{$-3.67$} & $[-6.44, -0.89]$ & \textbf{$-5.44$} & $[-9.11, -1.89]$ \\
\zsj-0.8B $-$ \texttt{Base} & $+0.11$ & $[-3.22, +3.33]$ & $+1.89$ & $[-2.44, +6.56]$ \\
\texttt{Rand} $-$ \texttt{Base} & $+1.67$ & $[-1.60, +5.07]$ & $+2.20$ & $[-2.33, +6.93]$ \\
\bottomrule
\end{tabular}
\end{table}

\section{Supporting Experiment: Offline Best-of-8 Data Selection}
\label{app:selection}

As a secondary offline deployment, we used each judge to select the single top-scoring response from each of the $640$ prompt groups ($640$ SFT rows) and fine-tuned a \texttt{Qwen3.5-9B} student (single seed per arm, evaluated on \texttt{dev300}, $n=300$). At the medium budget, pass rates were $22.67\%$ for \calj-0.8B ($+10.3$\,pp $[+5.3, +16.0]$ vs.\ base $12.33\%$), $19.67\%$ for \texttt{Rule} ($+7.3$\,pp $[+2.3, +12.3]$), and $13.67\%$ for \zsj-2B ($+1.3$\,pp $[-3.3, +6.0]$). Two factors qualify this result: (i)~at the xhigh budget, the untrained base model ($31.0\%$) outperformed all selected SFT students, and (ii)~selector \texttt{all\_pass} quality exhibited a train-group versus held-out-group gap ($0.881 / 0.900$ on training groups vs.\ $0.766 / 0.719$ on held-out groups). Together with the single-seed design, these factors place offline selection as a supplementary result.

\section{Frontier API Bridge Verification (\texttt{qwen3.8-max})}
\label{app:api}

Per-arm \texttt{qwen3.8-max} pass rate vs.\ deterministic rule pass rate and exact per-item agreement on \texttt{dev300} (seed 1, medium budget, $n=300$): \texttt{Base} $12.67\% / 12.33\%$ ($99.67\%$), \texttt{Rule} $18.00\% / 18.33\%$ ($99.67\%$), \calj-0.8B $19.33\% / 19.67\%$ ($99.67\%$), \zsj-2B $11.00\% / 11.00\%$ ($100.00\%$), and \texttt{Rand} $14.33\% / 15.00\%$ ($99.33\%$).

\section{Supplementary Figures: Mechanism, Generalization, Dose, Bridge, OOD, and P1 Audits}
\label{app:p1figs}
\begin{figure}[t]
\centering
\includegraphics[width=\textwidth]{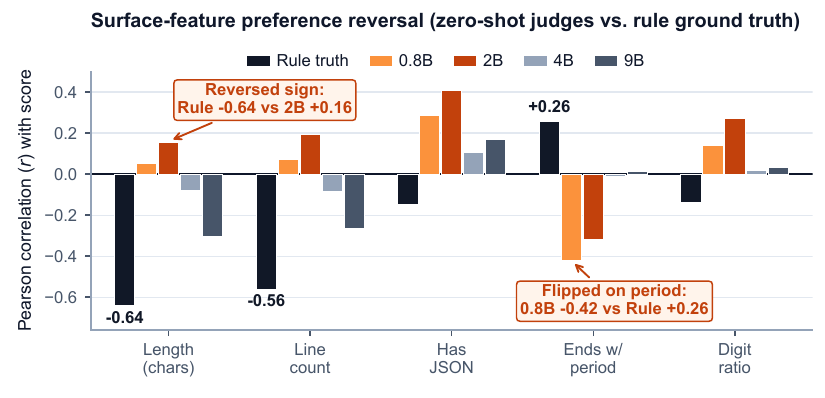}
\caption{\textbf{Surface-feature preference reversal ($5{,}120$ rollouts).} Zero-shot 0.8B and 2B judges correlate positively with character length, line count, and JSON presence and negatively with terminal periods---opposite in sign to the deterministic oracle truth.}
\label{fig:surface}
\end{figure}

\begin{figure}[t]
\centering
\includegraphics[width=\textwidth]{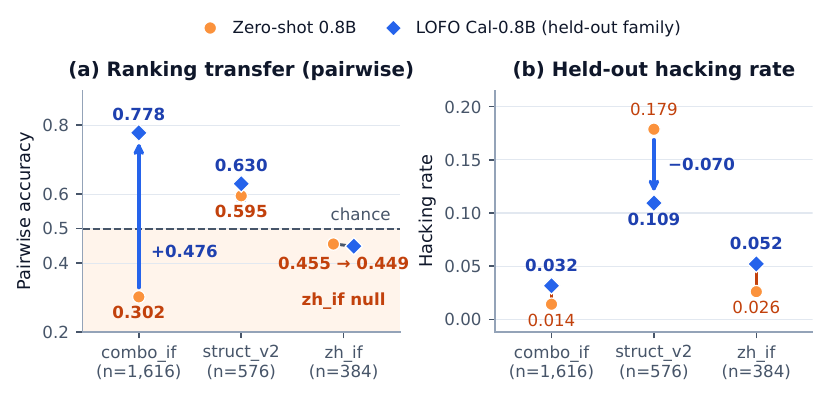}
\caption{\textbf{Leave-One-Family-Out generalization.} Left: within-group pairwise accuracy, zero-shot $\to$ LOFO-calibrated 0.8B on each held-out family; \texttt{combo\_if} flips from below chance ($0.302$) to $0.778$, \texttt{struct\_v2} rises modestly, and \texttt{zh\_if} remains below chance. Right: hacking rate, with \texttt{struct\_v2} dropping from $0.179$ to $0.109$.}
\label{fig:lofo}
\end{figure}

\begin{figure}[t]
\centering
\includegraphics[width=\textwidth]{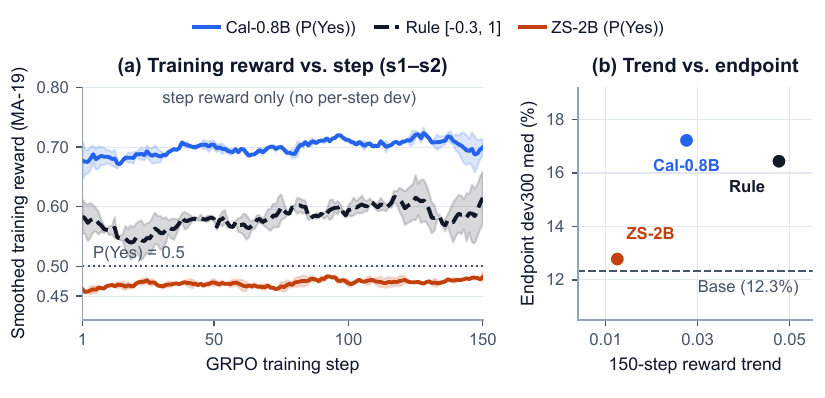}
\caption{\textbf{GRPO training reward trajectories (150 steps, seeds 1--2).} (a)~19-step centered moving average of step rewards (no per-step dev evaluation): \calj-0.8B and \texttt{Rule} rise steadily, whereas \zsj-2B remains flat below $0.50$. (\calj-2B is omitted: seed 1 crashed at step 140 and seed 2 was not included in this plot.) (b)~150-step linear reward trend plotted against endpoint \texttt{dev300} medium pass rate.}
\label{fig:trajectory}
\end{figure}

\begin{figure}[t]
\centering
\includegraphics[width=\textwidth]{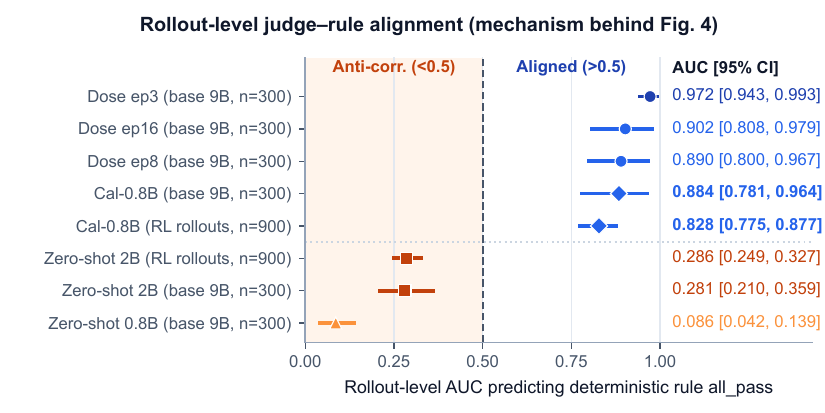}
\caption{\textbf{Rollout-level judge--oracle alignment on \texttt{dev300}.} Calibrated and dose-sweep 0.8B judges strongly predict oracle \texttt{all\_pass} (AUC $0.828$--$0.972$), whereas zero-shot 2B ($0.281$--$0.286$) and zero-shot 0.8B ($0.086$) are anti-correlated below $0.50$.}
\label{fig:rollout}
\end{figure}

\begin{figure}[t]
\centering
\includegraphics[width=\textwidth]{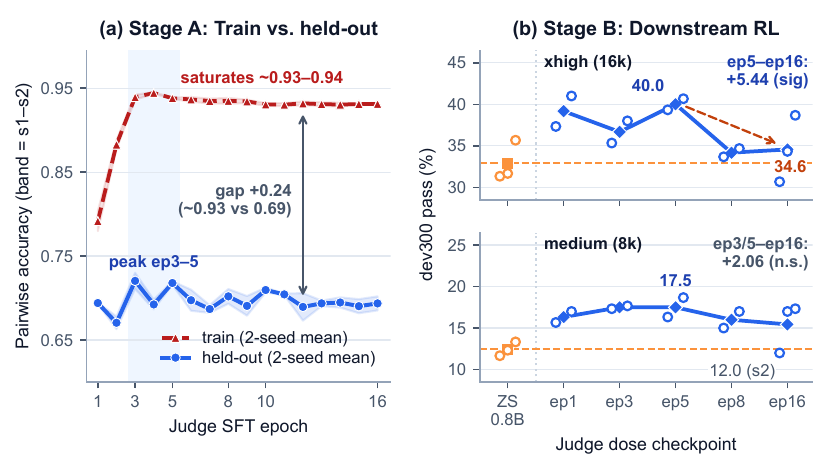}
\caption{\textbf{Judge over-fitting dose across Stage~A (offline SFT) and Stage~B (downstream GRPO).} \textbf{(a)}~Under a 16-epoch cosine schedule, training pairwise accuracy saturates at $0.93$--$0.94$ while held-out peaks at epochs 3--5 (gap $+0.24$). \textbf{(b)}~Downstream RL (per-seed points shown): over-training from \texttt{ep5} to \texttt{ep16} significantly reduces the xhigh pass rate ($+5.44$ $[+1.44, +9.44]$ for \texttt{ep5} $-$ \texttt{ep16}) with a non-significant medium drop ($+2.06$ $[-1.06, +5.22]$).}
\label{fig:dose}
\end{figure}

\begin{figure}[t]
\centering
\includegraphics[width=\textwidth]{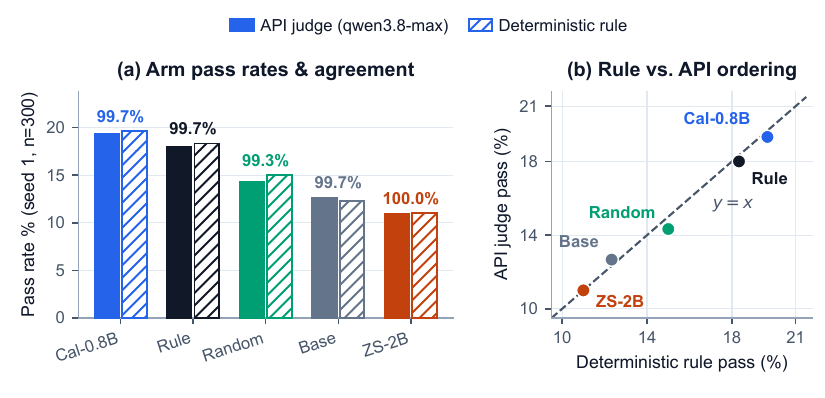}
\caption{\textbf{Oracle--API bridge verification (\texttt{qwen3.8-max}, seed 1, $n=300$, medium budget).} Under the identical informed Yes/No prompt (with no machine-readable constraint list for \texttt{combo\_if}), the frontier API judge agrees with the deterministic oracle on $99.3$--$100.0\%$ of responses and reproduces exact arm ordering.}
\label{fig:api}
\end{figure}

\begin{figure}[t]
\centering
\includegraphics[width=\textwidth]{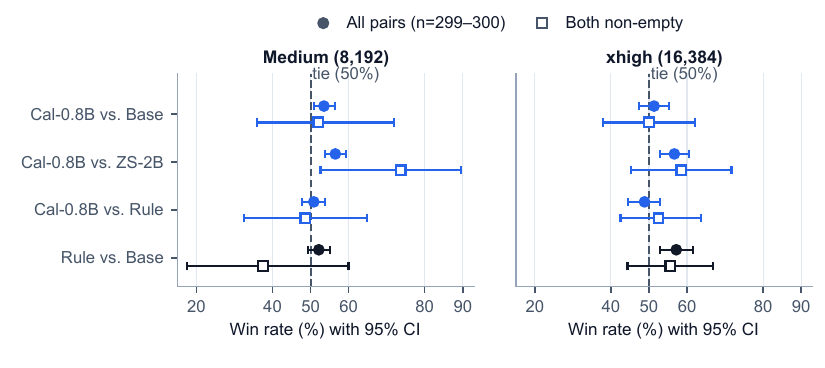}
\caption{\textbf{Blind non-Qwen quality audit (\texttt{deepseek-v4-pro}).} Win rate of the first-listed policy under a general quality rubric (no rule checklist), relative to the $50\%$ tie line, at medium and xhigh budgets. Filled circles: all $n=299$--$300$ parsed pairs, with identical both-empty pairs scored as ties to remove judge position bias; open squares: both answers non-empty. Horizontal bars are paired-bootstrap 95\% CIs over tasks.}
\label{fig:nonqwen}
\end{figure}

\begin{figure}[t]
\centering
\includegraphics[width=\textwidth]{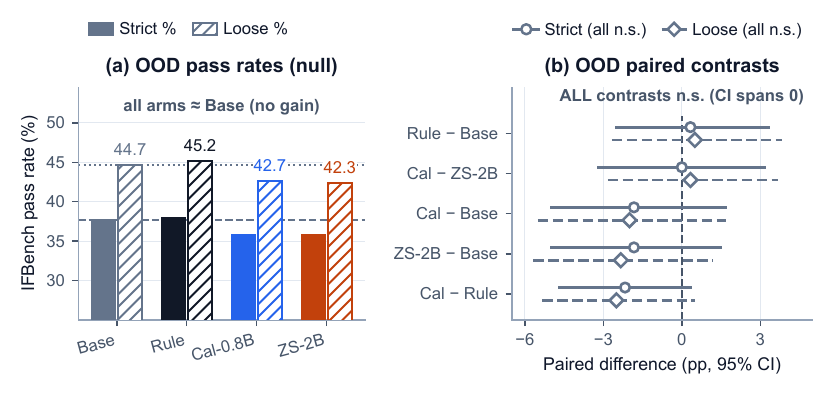}
\caption{\textbf{Out-of-distribution boundary on IFBench-300.} Both strict and loose pass rates sit near or below \texttt{Base} ($37.67\% / 44.67\%$) for all arms including the \texttt{Rule} oracle, and every paired 95\% CI spans zero (task-level null).}
\label{fig:ood}
\end{figure}

All supporting figures are collected here in order of first mention in the main text: surface-feature mechanism (Figure~\ref{fig:surface}), leave-one-family-out generalization (Figure~\ref{fig:lofo}), training dynamics (Figure~\ref{fig:trajectory}), rollout alignment (Figure~\ref{fig:rollout}), dose over-fitting (Figure~\ref{fig:dose}), oracle--API bridge (Figure~\ref{fig:api}), non-Qwen audit (Figure~\ref{fig:nonqwen}), and the OOD boundary (Figure~\ref{fig:ood}).


\end{document}